\documentclass[11pt]{article}
\usepackage[final]{acl}
\usepackage{times}
\usepackage{latexsym}
\usepackage[T1]{fontenc}
\usepackage[utf8]{inputenc}
\usepackage{microtype}
\IfFileExists{inconsolata.sty}{\usepackage{inconsolata}}{}
\usepackage{booktabs,multirow,adjustbox,makecell}
\usepackage{amsmath}
\usepackage{float}

\title{W\"{u}NLP at COILD-INDIC-MT 2026: LoRA-Tuned LLMs for Direct\\Indic--Indic Translation and the Cost of Romanization}

\author{
  \mdseries
  \textbf{Ravi Kiran Chikkala\textsuperscript{1}},
  \textbf{Sukannya Purkayastha\textsuperscript{1}},
  \textbf{Jemsungba Walling\textsuperscript{2}},
\\
  \textbf{Lennart Keller\textsuperscript{1}},
  \textbf{Goran Glava\v{s}\textsuperscript{1}}
\\[4pt]
  \textsuperscript{1}Center for Artificial Intelligence and Data Science (CAIDAS),
\\
  Julius-Maximilians-Universit\"at W\"urzburg, Germany
\\
  \textsuperscript{2}Independent Researcher
\\
  \small{\textbf{Correspondence:} \href{mailto:ravi-kiran.chikkala@stud-mail.uni-wuerzburg.de}{\texttt{ravi-kiran.chikkala@stud-mail.uni-wuerzburg.de}}}
}

\begin{document}
\maketitle

\begin{abstract}
We present our submission to the COILD-INDIC-MT 2026 shared task, which focuses on direct translation across six pairs of Indian languages, facilitating machine translation for under-resourced Indian languages. Specifically, we participate in the unconstrained track, which permits fine-tuning of pretrained models. Within this setting, we evaluate open-source decoder-only large language models (LLMs) using zero-shot and few-shot prompting, as well as LoRA-based fine-tuning approaches. Our submitted systems are based on Sarvam-30B and Gemma-3-12B, fine-tuned jointly across 12 translation directions using native scripts. Our team, W\"{u}NLP, secured first place in the unconstrained track, achieving the best performance across all 12 translation directions. The code for our experiments is publicly available at~\url{https://github.com/formallinguist/Icon_2026}.
\end{abstract}

\section{Introduction}
India is a multilingual country, with languages belonging predominantly to four language families: Indo-Aryan, Dravidian, Austroasiatic, and Tibeto-Burman~\cite{srivastava-bhat-2013-transliteration}. Due to this linguistic diversity, machine translation (MT) between Indian languages often relies on English or Hindi as an intermediary language~\cite{mhaskar-bhattacharyya-2022-multiple}. However, many Indian languages are spoken in geographically adjacent regions and share lexical similarities, creating opportunities for direct translation between them~\cite{kumar-etal-2021-different,pal-zampieri-2020-neural}. To promote direct MT between Indian languages without relying on English or Hindi as pivot languages, the COILD-INDIC-MT 2026 shared task~\cite{coild-st-2026-findings} focuses on six language pairs in both translation directions: Assamese--Bodo, Bengali--Odia, Gujarati--Marathi, Dogri--Punjabi, Kannada--Malayalam, and Urdu--Sindhi. We participate in Track 2 of the Shared Task (Open, unconstrained), which allows participants to fine-tune open-source language models. 
Henceforth, we evaluate open-source decoder-only large language models (LLMs) using zero-shot~\cite{brown2020language}, few-shot prompting~\cite{brown2020language}, and parameter-efficient fine-tuning (PEFT) methods, such as Low-Rank Adaptation (LoRA)~\cite{hu2022lora}. We perform these experiments on three versions of the dataset: (i) based on the \underline{original native script}, and two latin script-centered transliterated or \underline{romanized} versions: (ii) one obtained using  \texttt{uroman}~\cite{hermjakob-etal-2018-box} that relies on deterministic phonemic romanization, (iii) one generated via \texttt{IndicXlit}~\cite{madhani-etal-2023-aksharantar}, which uses learned, colloquial romanization respectively.

Our experiments show that PEFT using LoRA, with as few as 6,000 training pairs per direction, substantially outperforms prompting-based approaches on the development (dev) set, using the native-script variant of the dataset. In the official evaluation, our systems, fine-tuned on the full training set of 28,000 native-script training pairs per direction, secure first place in the unconstrained track, achieving the best results across all 12 translation directions on the official test set.

\section{Related Work}

\subsection{MT for Indian Languages}
Large parallel corpora and multilingual neural machine translation (NMT) models have shown improved translation performance for Indian languages. \citet{ramesh-etal-2022-samanantar} release Indic-Trans that supports translation between English and 11 indic languages trained on a parallel corpus. Building on this effort, \citet{gala2023indictrans} release IndicTrans2 which supports translation across 22 scheduled Indian languages. 

\subsection{LLMs for MT}
LLMs can perform translation through zero-shot or few-shot prompting, that is, using either an instruction alone or a small number of translation examples in the prompt~\cite{brown2020language}. For MT, the quality and selection of these examples play a crucial role in translation performance~\cite{vilar-etal-2023-prompting}. Although general-purpose LLMs demonstrate strong translation capabilities for high-resource languages, they often struggle with low-resource language pairs~\cite{zhu-etal-2024-multilingual}. Fine-tuning pretrained LLMs on parallel data can help address this limitation by improving translation quality, even when only limited training data is available~\cite{ICLR2024_0b9536e1}. Additionally, PEFT methods, such as LoRA~\cite{hu2022lora}, reduce the computational and memory costs associated with fine-tuning by freezing model parameters.

\subsection{Scripts and Romanization}
Most Indic scripts share structural features because they originate from Brahmi script~\cite{khemchandani-etal-2021-exploiting}. As such, the major Indic translation model, IndicTrans uses a common Devanagari representation to improve subword sharing across languages~\cite{ramesh-etal-2022-samanantar}. However, Latin-centered transliteration, or romanization, offers an alternative means of bridging script differences, including those of Perso-Arabic, by converting text into the widely adopted Latin script~\cite{daniels1996world}. It has therefore been explored as an effective method for improving NMT~\cite{amrhein-sennrich-2020-romanization} and large-scale language adaptation for multilingual models~\cite{purkayastha-etal-2023-romanization} using romanization tools such as \texttt{uroman}~\cite{hermjakob-etal-2018-box}. More recent work also investigates its use with generative LLMs~\citep{husain-etal-2024-romansetu}. In a similar effort,~\citet{10888774} use a lexicon and an n-gram language model with beam search to convert the \texttt{uroman} output of a speech recognition model into native script, an approach termed Massively Multilingual Speech (MMS) zero-shot. In our experiments, we adapt the method of~\citet{10888774} from speech to text input and apply it to the romanized translations generated by LLMs to convert them into the native script. This step ensures that the final translations conform to the writing systems of the target languages, allowing them to be evaluated against the native-script references.

\section{Data}
\begin{table}[t]
\centering\footnotesize\setlength{\tabcolsep}{2.2pt}
\begin{tabular}{llrrr}
\toprule
\textbf{Language pair} & \textbf{Scripts} & \textbf{Train} & \textbf{Dev} & \textbf{Test} \\
\midrule
Assamese--Bodo     & Beng / Deva & 28,000 & 500 & 500 \\
Bengali--Odia      & Beng / Orya & 28,000 & 500 & 500 \\
Gujarati--Marathi  & Gujr / Deva & 28,000 & 500 & 500 \\
Dogri--Punjabi     & Deva / Guru & 28,000 & 500 & 500 \\
Kannada--Malayalam & Knda / Mlym & 28,000 & 500 & 500 \\
Urdu--Sindhi       & Arab / Deva & 28,000 & 500 & 500 \\
\midrule
\textbf{Total}     &             & 168,000 & 6,000 & 6,000 \\
\bottomrule
\end{tabular}
\caption{Language pairs, scripts and data sizes. Scripts: Beng = Bengali--Assamese, Deva = Devanagari, Orya = Odia, Gujr = Gujarati, Guru = Gurmukhi, Knda = Kannada, Mlym = Malayalam, Arab = Perso-Arabic. \emph{Train}: parallel sentence pairs, each used in both translation directions; \emph{Dev}, \emph{Test}: sentences per direction, with totals over all 12 directions.}
\label{tab:data}
\end{table}

The shared task uses the COILD corpus~\cite{coild-main} and covers six pairs of languages, each translated in both directions, see Table~\ref{tab:data}. Out of the 12 languages in the dataset, nine of them belong to the Indo-Aryan language family. Of the remaining three languages, Bodo belongs to the Tibeto-Burman family, while Kannada and Malayalam belong to the Dravidian language family. Each language pair involves two different writing systems. In the dataset, the training set contains 28,000 parallel pairs for each of the six language pairs (168,000 in total). Using both translation directions gives 336,000 training samples. The dev and test sets contain 500 pairs per direction (6,000 in total). The test references are hidden, and test scores are computed by the organizers. At most 13 parallel sentence pairs per language pair are exact duplicates. Only eight sentences from the dev set and five sentences from the test set occur in the training data. Sentences contain 11--19 words on average, with the shortest sentences occurring in the Dravidian languages Kannada (11.7 words) and Malayalam (11.2 words), and the longest in Dogri and Punjabi (19.3 words). We perform whitespace normalization as the sole preprocessing step, and employ only the official dataset for training and evaluation. We romanize the training and dev sets using \texttt{uroman} and \texttt{IndicXlit} for our experiments with romanized variants.

\section{Methodology and Experiments}

In this section, we discuss the methodology and experimental setup. We investigate two approaches: (1) prompting, which includes zero-shot and few-shot prompting~\cite{brown2020language}, and (2) fine-tuning using LoRA~\cite{hu2022lora}. We evaluate the generated outputs on the dev set using chrF++~\cite{popovic-2017-chrf} via SacreBLEU~\cite{post-2018-call}.

\subsection{Prompting}
\label{sec:prompting}
In the zero-shot setting, the model receives only the instruction and the source sentence. However, for the few-shot experiments in the 1- and 3-shot settings, we add 1 or 3 example translations, drawn from a fixed random pool of 200 short training pairs of the same direction and varied across input sentences. The source is provided in the native-script, in \texttt{uroman} or \texttt{IndicXlit}, whereas the output is always generated in the native-script. (cf. Figures~\ref{fig:prompt-zero} and~\ref{fig:prompt-few} in Appendix~\ref{app:prompts} for the prompt templates.)

\subsection{LoRA Fine-Tuning}
In this approach, we integrate low-rank adaptation modules into the LLMs while keeping the original model parameters frozen during fine-tuning~\cite{hu2022lora}. We train multilingual and romanized variants as discussed below.

\subsubsection{Multilingual Adapter}
We train a \emph{single}
multilingual LoRA adapter for each base model and source input format (native-script, romanized via \texttt{uroman}, or \texttt{IndicXlit}), using the prompt in Figure~\ref{fig:prompt-multi} (Appendix~\ref{app:prompts}). Each adapter is trained on all 12 translation directions together. The source text is provided in the selected input format, while the output is always generated in the native-script. We use two training data sizes: \textbf{6k} (up to 6,000 sentence pairs per direction) and \textbf{28k} (the full training set). 

\subsubsection{Romanization Adapters}

We train a romanization adapter in all 12 directions using the entire training set romanized via \texttt{uroman}. Refer to Figure~\ref{fig:prompt-rom} in Appendix~\ref{app:prompts} for the prompt template. Since we rely on MMS zero-shot decoding to convert the romanized outputs back into their native scripts (\nameref{par:exp3}) which uses \texttt{uroman} as its romanization tool, we therefore consistently use \texttt{uroman} across our romanization experiments. We evaluate the \texttt{uroman} outputs in three ways: against \texttt{uroman}-romanized references (\nameref{par:exp1}) and against native-script references after converting the outputs back to native scripts, either word by word using a lexicon (\nameref{par:exp2}) or using MMS zero-shot decoding (\nameref{par:exp3}).


\subsection{Experiments} \label{sec:exp}
In our experiments, we use six open-source LLMs from three categories, as shown in Table~\ref{tab:models}: one Indic-focused model (Sarvam-30B~\citep{sarvam_sovereign_models}), four general-purpose multilingual models (Gemma-3-12B~\citep{gemma_2025}, Qwen3-14B~\citep{qwen3technicalreport}, Tiny-Aya-Fire-3B~\citep{salamanca2026tinyayabridgingscale}, and Llama-3.1-8B~\citep{llama31-8b-instruct}), and one translation-specialized model (Hunyuan-MT-7B~\citep{hunyuanmt2025}). We discuss the results for Sarvam-30B and Gemma-3-12B in Tables~\ref{tab:results} and~\ref{tab:uroman} which form the basis of our submitted systems. The results for all six models are provided in Tables~\ref{tab:results-full} and~\ref{tab:uroman-full} (see Appendix~\ref{app:full-results}). Implementation details and computational resources for all experiments are provided in Appendices~\ref{app:impl} and~\ref{app:compute}.

\begin{table}[H]
\centering\small\setlength{\tabcolsep}{4pt}
\begin{adjustbox}{max width=\columnwidth}
\begin{tabular}{lrr}
\toprule
\textbf{Model} & \textbf{Parameters} & \textbf{Languages} \\
\midrule
Sarvam-30B  & 30B & 23 \\
Gemma-3-12B-it  & 12B & 140+ \\
Qwen3-14B  & 14B & 119 \\
Tiny-Aya-Fire-3B  & 3B & 70+ \\
Llama-3.1-8B-Instruct & 8B & 8 \\
Hunyuan-MT-7B  & 7B & 33 \\
\bottomrule
\end{tabular}
\end{adjustbox}
\caption{Models used in our experiments.}
\label{tab:models}
\end{table}

\paragraph{Baselines.} We use two complementary baselines to evaluate our LLM-based systems. As a lower bound, a transliteration-only baseline (\emph{Translit.}) converts the source text into the target script using \texttt{IndicXlit}~\cite{madhani-etal-2023-aksharantar}. We choose \texttt{IndicXlit} because it achieves state-of-the-art results on the Dakshina benchmark~\cite{roark-etal-2020-processing}. This baseline performs script conversion without translation, measuring the extent to which script conversion alone facilitates cross-lingual transfer. Additionally, for Indic-to-Indic translation, we use IndicTrans2-1B~\cite{gala2023indictrans} (\emph{IT2-1B}) without fine-tuning as a reference point for comparing our LLM-based systems against an established dedicated neural MT model for Indian languages.

\paragraph{Uroman Output Evaluation.}\phantomsection\label{par:exp1}
We evaluate the LLM-generated \texttt{uroman} outputs directly against the romanized dev set references to assess translation quality independently of script conversion.

\paragraph{Lexicon-Based Conversion.}\phantomsection\label{par:exp2}
We convert romanized outputs into native scripts using word-level lexicons constructed from the training data. Each \texttt{uroman} word is mapped to its most frequent native-script equivalent. For out-of-vocabulary words, we use the most similar lexicon entry with the same initial letter if its similarity score is at least 0.6; otherwise, the word remains unchanged. We evaluate the converted outputs against the native-script references.

\paragraph{MMS Zero-shot Decoding.}\phantomsection\label{par:exp3}
We apply the MMS zero-shot decoding approach~\citep{10888774} to convert romanized outputs into native scripts. Unlike \nameref{par:exp2}, this method jointly decodes the entire sequence using a beam-search lexicon decoder. We optionally incorporate unigram or trigram language models trained on native-script training data. Following~\citet{10888774}, we tune the decoding parameters on 25 dev sentences per translation direction.

\paragraph{Oracle.}
We apply both conversion methods (\nameref{par:exp2} and \nameref{par:exp3}) to the gold \texttt{uroman} references, i.e., the reference translations romanized with \texttt{uroman}, and compare their outputs against the original native-script references to estimate conversion errors independently of translation errors.

\begin{table*}[!t]
\centering\scriptsize\setlength{\tabcolsep}{3pt}\renewcommand{\arraystretch}{0.92}
\begin{adjustbox}{max width=\textwidth, max totalheight=0.5\textheight}
\begin{tabular}{lll cc ccc ccc ccc ccc ccc}
\toprule
 & & & \multicolumn{2}{c}{\textbf{Baselines}} & \multicolumn{3}{c}{\textbf{Zero-shot}} & \multicolumn{3}{c}{\textbf{1-shot}} & \multicolumn{3}{c}{\textbf{3-shot}} & \multicolumn{3}{c}{\textbf{LoRA (6k)}} & \multicolumn{3}{c}{\textbf{LoRA (28k)}} \\
\cmidrule(lr){4-5}\cmidrule(lr){6-8}\cmidrule(lr){9-11}\cmidrule(lr){12-14}\cmidrule(lr){15-17}\cmidrule(lr){18-20}
\textbf{Pair} & \textbf{Directions} & \textbf{Model} & Translit. & IT2-1B & nat. & uro. & xlit & nat. & uro. & xlit & nat. & uro. & xlit & nat. & uro. & xlit & nat. & uro. & xlit \\
\midrule
\multirow{4}{*}{Assamese--Bodo} & \multirow{2}{*}{asm$\rightarrow$brx} & Sarvam-30B & \multirow{2}{*}{23.9} & \multirow{2}{*}{37.6} & \textbf{7.7} & 2.2 & 4.4 & \textbf{12.0} & 7.5 & 7.9 & 9.4 & \textbf{11.9} & 6.9 & \textbf{51.2} & 47.9 & 49.4 & 53.5 & 51.8 & 52.3 \\
 &  & Gemma-3-12B &  &  & 4.6 & 6.2 & 5.0 & 8.3 & 8.5 & 8.3 & 10.4 & 9.5 & 9.5 & 42.6 & 36.5 & 33.0 & \underline{\textbf{54.1}} & 51.0 & 50.2 \\
\addlinespace[2pt]
 & \multirow{2}{*}{brx$\rightarrow$asm} & Sarvam-30B & \multirow{2}{*}{26.0} & \multirow{2}{*}{39.1} & \textbf{21.3} & 6.2 & 11.7 & \textbf{40.1} & 10.8 & 26.1 & \textbf{38.8} & 12.2 & 26.9 & \textbf{53.3} & 45.1 & 48.4 & \underline{\textbf{55.5}} & 52.0 & 52.5 \\
 &  & Gemma-3-12B &  &  & 10.7 & 10.6 & 10.9 & 11.1 & 11.4 & 12.3 & 12.4 & 12.1 & 13.6 & 38.9 & 36.3 & 33.7 & 50.9 & 49.8 & 49.1 \\
\addlinespace[3pt]
\multirow{4}{*}{Bengali--Odia} & \multirow{2}{*}{ben$\rightarrow$ory} & Sarvam-30B & \multirow{2}{*}{35.2} & \multirow{2}{*}{39.4} & \textbf{37.7} & 24.7 & 30.5 & \textbf{44.1} & 29.2 & 34.5 & \textbf{43.1} & 30.3 & 35.2 & \textbf{63.5} & 59.3 & 60.0 & \underline{\textbf{64.3}} & 61.9 & 62.2 \\
 &  & Gemma-3-12B &  &  & 31.2 & 27.2 & 26.2 & 36.2 & 28.0 & 29.9 & 42.1 & 29.4 & 30.7 & 57.9 & 55.0 & 54.3 & 62.1 & 60.4 & 59.4 \\
\addlinespace[2pt]
 & \multirow{2}{*}{ory$\rightarrow$ben} & Sarvam-30B & \multirow{2}{*}{38.9} & \multirow{2}{*}{43.4} & 9.6 & 13.4 & 20.4 & 31.0 & 26.0 & 38.2 & 33.4 & 30.2 & 37.0 & \textbf{61.0} & 58.1 & 58.3 & 61.1 & 60.3 & 60.1 \\
 &  & Gemma-3-12B &  &  & \textbf{33.4} & 28.1 & 29.1 & \textbf{41.9} & 29.9 & 32.9 & \textbf{45.4} & 30.7 & 32.7 & 60.5 & 57.4 & 56.4 & \underline{\textbf{62.1}} & 61.0 & 60.4 \\
\addlinespace[3pt]
\multirow{4}{*}{Gujarati--Marathi} & \multirow{2}{*}{guj$\rightarrow$mar} & Sarvam-30B & \multirow{2}{*}{35.6} & \multirow{2}{*}{47.8} & 16.5 & 15.2 & 18.6 & 33.8 & 22.7 & 27.2 & 32.6 & 24.9 & 30.5 & 65.4 & 60.5 & 61.1 & 66.7 & 64.0 & 63.9 \\
 &  & Gemma-3-12B &  &  & \textbf{44.5} & 28.6 & 31.0 & \textbf{44.1} & 30.6 & 31.9 & \textbf{44.0} & 31.4 & 33.1 & \textbf{65.9} & 59.5 & 58.6 & \underline{\textbf{67.8}} & 64.6 & 63.5 \\
\addlinespace[2pt]
 & \multirow{2}{*}{mar$\rightarrow$guj} & Sarvam-30B & \multirow{2}{*}{37.3} & \multirow{2}{*}{47.1} & 43.7 & 21.5 & 28.2 & \textbf{59.1} & 30.1 & 46.5 & \textbf{57.9} & 34.9 & 44.3 & \textbf{67.6} & 63.6 & 64.6 & 68.9 & 66.9 & 66.9 \\
 &  & Gemma-3-12B &  &  & \textbf{48.8} & 30.5 & 34.3 & 49.7 & 32.4 & 35.7 & 49.9 & 33.9 & 37.0 & 67.3 & 62.2 & 61.5 & \underline{\textbf{69.2}} & 66.4 & 65.3 \\
\addlinespace[3pt]
\multirow{4}{*}{Dogri--Punjabi} & \multirow{2}{*}{doi$\rightarrow$pan} & Sarvam-30B & \multirow{2}{*}{39.2} & \multirow{2}{*}{49.1} & 36.1 & 20.5 & 23.8 & \textbf{51.8} & 27.5 & 30.7 & \textbf{49.8} & 28.6 & 31.2 & \textbf{68.3} & 65.1 & 65.0 & \underline{\textbf{69.6}} & 68.1 & 68.5 \\
 &  & Gemma-3-12B &  &  & \textbf{38.0} & 29.3 & 31.2 & 39.7 & 31.8 & 34.3 & 41.1 & 33.4 & 35.6 & 66.1 & 63.5 & 63.2 & 68.8 & 68.1 & 67.4 \\
\addlinespace[2pt]
 & \multirow{2}{*}{pan$\rightarrow$doi} & Sarvam-30B & \multirow{2}{*}{37.3} & \multirow{2}{*}{42.6} & \textbf{4.3} & 1.6 & 3.9 & 18.1 & 13.2 & 21.7 & 22.4 & 16.9 & 25.1 & \textbf{59.9} & 54.8 & 57.1 & 62.7 & 60.7 & 61.0 \\
 &  & Gemma-3-12B &  &  & 2.8 & 3.2 & 3.7 & \textbf{21.8} & 15.0 & 16.8 & \textbf{25.9} & 20.7 & 22.9 & 59.7 & 58.5 & 57.7 & \underline{\textbf{63.8}} & 62.1 & 62.3 \\
\addlinespace[3pt]
\multirow{4}{*}{Kannada--Malayalam} & \multirow{2}{*}{kan$\rightarrow$mal} & Sarvam-30B & \multirow{2}{*}{30.3} & \multirow{2}{*}{35.8} & \textbf{34.3} & 16.2 & 23.3 & \textbf{45.9} & 22.7 & 37.6 & \textbf{46.1} & 25.2 & 38.1 & \textbf{60.1} & 55.4 & 58.8 & \underline{\textbf{61.7}} & 58.8 & 59.4 \\
 &  & Gemma-3-12B &  &  & 23.4 & 17.5 & 19.5 & 19.5 & 17.9 & 19.3 & 22.4 & 18.5 & 20.9 & 56.4 & 49.1 & 49.2 & 59.3 & 54.8 & 55.2 \\
\addlinespace[2pt]
 & \multirow{2}{*}{mal$\rightarrow$kan} & Sarvam-30B & \multirow{2}{*}{30.4} & \multirow{2}{*}{36.1} & 10.9 & 8.4 & 13.2 & \textbf{38.0} & 15.2 & 36.9 & \textbf{39.8} & 17.9 & 39.0 & \textbf{61.7} & 50.6 & 59.2 & \underline{\textbf{62.9}} & 57.2 & 61.0 \\
 &  & Gemma-3-12B &  &  & \textbf{33.1} & 15.3 & 19.2 & 35.0 & 17.5 & 21.3 & 35.6 & 18.3 & 22.8 & 59.5 & 48.2 & 49.4 & 61.7 & 55.6 & 55.9 \\
\addlinespace[3pt]
\multirow{4}{*}{Urdu--Sindhi} & \multirow{2}{*}{urd$\rightarrow$snd} & Sarvam-30B & \multirow{2}{*}{27.4} & \multirow{2}{*}{24.6} & \textbf{3.7} & 1.0 & 3.6 & 11.3 & 6.0 & \textbf{13.5} & 14.7 & 9.1 & \textbf{16.1} & \textbf{47.6} & 39.6 & 45.0 & 50.0 & 46.2 & 48.0 \\
 &  & Gemma-3-12B &  &  & 0.6 & 0.6 & 0.6 & 0.8 & 0.6 & 3.0 & 1.3 & 0.8 & 1.2 & 45.9 & 43.9 & 45.4 & \underline{\textbf{50.3}} & 49.0 & 48.9 \\
\addlinespace[2pt]
 & \multirow{2}{*}{snd$\rightarrow$urd} & Sarvam-30B & \multirow{2}{*}{30.0} & \multirow{2}{*}{34.5} & 8.9 & 5.6 & 8.3 & 20.7 & 14.8 & 19.5 & \textbf{29.1} & 19.4 & 23.6 & \textbf{59.9} & 56.5 & 54.7 & \underline{\textbf{61.9}} & 59.8 & 58.6 \\
 &  & Gemma-3-12B &  &  & \textbf{20.1} & 15.4 & 15.2 & \textbf{26.9} & 20.8 & 21.2 & 28.6 & 22.8 & 23.1 & 57.9 & 55.9 & 52.5 & 61.7 & 60.1 & 58.8 \\
\midrule
\textbf{Average} &  & Sarvam-30B & 32.6 & 39.8 & 19.6 & 11.4 & 15.8 & \textbf{33.8} & 18.8 & 28.4 & \textbf{34.8} & 21.8 & 29.5 & \textbf{59.9} & 54.7 & 56.8 & \underline{\textbf{61.6}} & 59.0 & 59.5 \\
\textbf{Average} &  & Gemma-3-12B & 32.6 & 39.8 & \textbf{24.3} & 17.7 & 18.8 & 27.9 & 20.4 & 22.2 & 29.9 & 21.8 & 23.6 & 56.6 & 52.2 & 51.2 & 61.0 & 58.6 & 58.0 \\
\bottomrule
\end{tabular}
\end{adjustbox}
\caption{chrF++ scores of our two submitted models, Sarvam-30B and Gemma-3-12B-it, on the official dev set (500 sentences per direction); results for all six models are given in Table~\ref{tab:results-full} (Appendix~\ref{app:full-results}). \textit{Baselines}: \textit{Translit.}: source converted into the target script with \texttt{IndicXlit}, no translation (floor); \textit{IT2-1B}: the dedicated NMT model IndicTrans2-1B, zero-shot (no fine-tuning) on native-script input. Source script fed to the model: \textit{nat.}\ = original; \textit{uro.}\ = romanized with \texttt{uroman} (deterministic, phonemic); \textit{xlit} = romanized with \texttt{IndicXlit} (learned, colloquial). Targets are always generated in the native-script. \textit{LoRA (6k)}: adapter trained on 6,000 pairs per direction; \textit{LoRA (28k)}: adapter trained on the full official training set (28,000 pairs per direction). LoRA adapters are trained jointly on all 12 directions. Best score per approach and direction in \textbf{bold} (over both models and input scripts); best score per direction \underline{underlined.}}
\label{tab:results}
\end{table*}

\begin{table}[!t]
\centering\footnotesize\setlength{\tabcolsep}{3pt}\renewcommand{\arraystretch}{0.9}
\begin{adjustbox}{max width=\columnwidth}
\begin{tabular}{llccccc}
\toprule
\textbf{Directions} & \textbf{Model} & \makecell{\textbf{Uroman}\\\textbf{Output}\\\textbf{Evaluation}} & \makecell{\textbf{Lexicon-}\\\textbf{Based}\\\textbf{Conversion}} & \multicolumn{3}{c}{\makecell{\textbf{MMS Zero-shot}\\\textbf{Decoding}}} \\
\cmidrule(lr){5-7}
 & & & & lexicon & +\,1-gr. & +\,3-gr. \\
\midrule
\multirow{3}{*}{asm$\rightarrow$brx} & Sarvam-30B & 43.2 & 42.6 & 36.6 & 42.6 & 43.1 \\
 & Gemma-3-12B & \textbf{48.2} & \textbf{47.4} & \textbf{40.8} & \textbf{47.5} & \textbf{48.0} \\
 & \textit{Oracle} & -- & \textit{90.5} & \textit{78.1} & \textit{91.5} & \textit{91.8} \\
\addlinespace[2pt]
\multirow{3}{*}{brx$\rightarrow$asm} & Sarvam-30B & 41.1 & 42.8 & 35.1 & 42.7 & 43.1 \\
 & Gemma-3-12B & \textbf{43.8} & \textbf{45.2} & \textbf{37.1} & \textbf{44.8} & \textbf{45.1} \\
 & \textit{Oracle} & -- & \textit{91.5} & \textit{75.7} & \textit{92.2} & \textit{92.4} \\
\addlinespace[3pt]
\multirow{3}{*}{ben$\rightarrow$ory} & Sarvam-30B & 55.0 & 55.4 & 44.5 & 55.2 & 55.6 \\
 & Gemma-3-12B & \textbf{58.6} & \textbf{57.6} & \textbf{46.8} & \textbf{57.8} & \textbf{58.0} \\
 & \textit{Oracle} & -- & \textit{92.1} & \textit{72.2} & \textit{92.8} & \textit{93.1} \\
\addlinespace[2pt]
\multirow{3}{*}{ory$\rightarrow$ben} & Sarvam-30B & 51.2 & 51.6 & 44.6 & 51.4 & 51.9 \\
 & Gemma-3-12B & \textbf{55.2} & \textbf{54.6} & \textbf{47.7} & \textbf{54.6} & \textbf{55.1} \\
 & \textit{Oracle} & -- & \textit{91.3} & \textit{80.0} & \textit{92.0} & \textit{92.4} \\
\addlinespace[3pt]
\multirow{3}{*}{guj$\rightarrow$mar} & Sarvam-30B & 56.7 & 55.7 & 48.9 & 56.0 & 56.6 \\
 & Gemma-3-12B & \textbf{58.9} & \textbf{57.0} & \textbf{50.8} & \textbf{57.1} & \textbf{57.7} \\
 & \textit{Oracle} & -- & \textit{89.2} & \textit{80.3} & \textit{90.5} & \textit{90.8} \\
\addlinespace[2pt]
\multirow{3}{*}{mar$\rightarrow$guj} & Sarvam-30B & 57.7 & 57.6 & 48.0 & 57.7 & 58.1 \\
 & Gemma-3-12B & \textbf{60.6} & \textbf{59.5} & \textbf{50.4} & \textbf{59.8} & \textbf{60.3} \\
 & \textit{Oracle} & -- & \textit{91.2} & \textit{79.1} & \textit{92.1} & \textit{92.4} \\
\addlinespace[3pt]
\multirow{3}{*}{doi$\rightarrow$pan} & Sarvam-30B & 58.6 & 59.5 & 46.2 & 59.0 & 59.6 \\
 & Gemma-3-12B & \textbf{63.9} & \textbf{63.3} & \textbf{50.3} & \textbf{63.1} & \textbf{63.6} \\
 & \textit{Oracle} & -- & \textit{94.4} & \textit{75.7} & \textit{94.8} & \textit{95.0} \\
\addlinespace[2pt]
\multirow{3}{*}{pan$\rightarrow$doi} & Sarvam-30B & 54.9 & 55.6 & 44.6 & 55.3 & 56.0 \\
 & Gemma-3-12B & \textbf{59.1} & \textbf{59.1} & \textbf{47.4} & \textbf{58.9} & \textbf{59.3} \\
 & \textit{Oracle} & -- & \textit{93.0} & \textit{73.6} & \textit{93.2} & \textit{93.5} \\
\addlinespace[3pt]
\multirow{3}{*}{kan$\rightarrow$mal} & Sarvam-30B & 43.8 & 43.5 & 41.5 & 43.1 & 43.8 \\
 & Gemma-3-12B & \textbf{46.1} & \textbf{44.4} & \textbf{43.4} & \textbf{44.3} & \textbf{44.9} \\
 & \textit{Oracle} & -- & \textit{82.0} & \textit{80.9} & \textit{83.1} & \textit{83.4} \\
\addlinespace[2pt]
\multirow{3}{*}{mal$\rightarrow$kan} & Sarvam-30B & 42.8 & 42.8 & 42.2 & 42.8 & 43.4 \\
 & Gemma-3-12B & \textbf{46.8} & \textbf{46.4} & \textbf{45.5} & \textbf{46.2} & \textbf{46.8} \\
 & \textit{Oracle} & -- & \textit{85.6} & \textit{83.5} & \textit{86.5} & \textit{86.9} \\
\addlinespace[3pt]
\multirow{3}{*}{urd$\rightarrow$snd} & Sarvam-30B & 39.3 & 41.9 & 31.6 & 41.7 & 42.1 \\
 & Gemma-3-12B & \textbf{44.6} & \textbf{46.4} & \textbf{35.5} & \textbf{46.5} & \textbf{46.8} \\
 & \textit{Oracle} & -- & \textit{91.4} & \textit{67.3} & \textit{91.9} & \textit{92.1} \\
\addlinespace[2pt]
\multirow{3}{*}{snd$\rightarrow$urd} & Sarvam-30B & 39.9 & 45.9 & 30.6 & 45.8 & 46.7 \\
 & Gemma-3-12B & \textbf{48.8} & \textbf{53.7} & \textbf{36.2} & \textbf{53.8} & \textbf{54.4} \\
 & \textit{Oracle} & -- & \textit{92.8} & \textit{61.6} & \textit{93.7} & \textit{94.0} \\
\midrule
\multirow{3}{*}{\textbf{Avg.}} & Sarvam-30B & 48.7 & 49.6 & 41.2 & 49.4 & 50.0 \\
 & Gemma-3-12B & \textbf{52.9} & \textbf{52.9} & \textbf{44.3} & \textbf{52.9} & \textbf{53.3} \\
 & \textit{Oracle} & -- & \textit{90.4} & \textit{75.7} & \textit{91.2} & \textit{91.5} \\
\bottomrule
\end{tabular}
\end{adjustbox}
\caption{chrF++ of our two submitted models for translating via  \texttt{uroman} (joint LoRA adapters, 28k training data, dev set); results for all six models are in Table~\ref{tab:uroman-full}. \textit{Uroman Output Evaluation}:  \texttt{uroman} output, scored against uroman-romanized references; \textit{Lexicon-Based Conversion}: converted to native script word by word with a lexicon; \textit{MMS Zero-shot Decoding}: converted with the decoding of MMS zero-shot, with the lexicon only (\textit{lexicon}) or with a unigram (\textit{1-gr.}) or trigram (\textit{3-gr.}) language model; Lexicon-Based Conversion and MMS Zero-shot Decoding are scored against the native references. \textit{Oracle}: the conversions applied to the gold  \texttt{uroman} references. Better of the two models in \textbf{bold}; -- = not applicable.}
\label{tab:uroman}
\end{table}
\section{Results and Discussion}

In this section, we discuss the results on the official dev set, reported in Tables~\ref{tab:results} and~\ref{tab:uroman}, as well as the results on the official test set, reported in Table~\ref{tab:test}.

\subsection{Prompting}

Here, we discuss the results of zero-shot and few-shot prompting presented in Table~\ref{tab:results}.

\noindent\textbf{Zero-shot.}
Under this setting, Gemma-3-12B performs best on mar$\rightarrow$guj with native-script input (48.8), possibly due to the linguistic similarity and shared vocabulary of the two languages, whereas it performs worst on urd$\rightarrow$snd (0.6) with same score in all three input scripts, because its output is in Perso-Arabic script while the  references are in Devanagari. The gap between the best and the worst scores is 48.2 chrF++ points. Only the best result outperforms both the baselines discussed in \S\ref{sec:exp}.

\noindent\textbf{1-shot.}
With one example, Sarvam-30B achieves the best result (59.1) in mar$\rightarrow$guj with native-script input, while Gemma-3-12B gives the worst result (0.6) in urd$\rightarrow$snd with \texttt{uroman} input. The gap between the best and worst results is 58.5 chrF++ points. Overall, providing a single example improves translation performance in almost all language directions. This improvement may be attributed to the example helping the models identify the target language, recognize the appropriate script, and adhere to the expected output format. However, for Gemma-3-12B in urd$\rightarrow$snd, the example brings no improvement with \texttt{uroman} input. Nine results in six directions beat baselines described in \S\ref{sec:exp} : Sarvam-30B with native-script input in mar$\rightarrow$guj, doi$\rightarrow$pan, kan$\rightarrow$mal, ben$\rightarrow$ory, brx$\rightarrow$asm and mal$\rightarrow$kan, Sarvam-30B with \texttt{IndicXlit} input in kan$\rightarrow$mal and mal$\rightarrow$kan, and Gemma-3-12B with native-script input in mar$\rightarrow$guj.

\noindent\textbf{3-shot.}
With three examples, Sarvam-30B achieves the best result (57.9) for mar$\rightarrow$guj using native-script input, while Gemma-3-12B achieves the worst result (0.8) for urd$\rightarrow$snd using \texttt{uroman} input. The gap between these results is 57.1 chrF++ points. In addition, ten results across six language directions outperform both baselines presented in \S\ref{sec:exp}. These include Sarvam-30B with native-script input in mar$\rightarrow$guj, doi$\rightarrow$pan, kan$\rightarrow$mal, ben$\rightarrow$ory, and mal$\rightarrow$kan; Sarvam-30B with \texttt{IndicXlit} input in mal$\rightarrow$kan and kan$\rightarrow$mal; and Gemma-3-12B with native-script input in mar$\rightarrow$guj, ory$\rightarrow$ben, and ben$\rightarrow$ory. However, compared with using a single example, using three examples leads to only small improvements in most cases. In particular, with native-script input, Sarvam-30B performs worse in half of the language directions.

\subsection{Multilingual Adapter}
\label{sec:multires}
Here we discuss the results on using multilingual adapters in terms of training data size and type of script usage.

\paragraph{6k vs 28k Training Pairs.} With only 6k training pairs per direction, both models clearly outperform prompting. Sarvam-30B achieves the best result for doi$\rightarrow$pan (68.3) with native-script input, likely due to the close linguistic relationship between Dogri and Punjabi. Gemma-3-12B performs worst on asm$\rightarrow$brx (33.0) with \texttt{IndicXlit} input, likely reflecting the linguistic distance between Assamese (Indo-Aryan) and Bodo (Tibeto-Burman). This is consistent with asm$\rightarrow$brx having the lowest transliteration baseline. The gap between the best and worst results is 35.3 chrF++ points. Here, all results beat both baselines described in~\S\ref{sec:exp}, except those of Gemma-3-12B in asm$\rightarrow$brx with \texttt{uroman} and \texttt{IndicXlit} input and in brx$\rightarrow$asm with all three input scripts. Using all 28k training pairs per direction leads to better performance. Sarvam-30B achieves the best result in doi$\rightarrow$pan with native-script input (69.6), while the worst performance is observed with Sarvam-30B in urd$\rightarrow$snd with \texttt{uroman} input (46.2). This could be attributed to the Perso-Arabic script in Urdu which does not mark short vowels, so words are recognized mainly by their consonant letters, several of which are merged during romanization. The performance gap between the best and worst results decreases to 23.4 chrF++ points. With the complete training data, all results beat both baselines discussed in~\S\ref{sec:exp} by at least 10 chrF++ points.

\paragraph{Native vs Romanized Scripts.} With the full training dataset, native-script input gives the best results for both models, consistently outperforming romanized input (\texttt{uroman} or \texttt{IndicXlit}). One likely reason is that romanization loses information: it can merge letters that the native scripts keep apart, such as long and short vowels or different consonants with similar sounds. Another reason is that the models have presumably seen these languages mostly in their native-scripts during pretraining, so romanized text is less familiar to them.

\subsection{Romanization Adapter}
Here, we discuss the results of the romanization experiments using \texttt{uroman}, shown in Table~\ref{tab:uroman}.

\paragraph{Uroman Output Evaluation.} Here, we evaluate \texttt{uroman} output against uroman-romanized references. Gemma-3-12B performs best in doi$\rightarrow$pan (63.9), while Sarvam-30B performs worst in urd$\rightarrow$snd (39.3). The gap between the best and worst results is 24.6 chrF++ points. As the references are romanized, these scores cannot be compared with the baselines discussed in ~\S\ref{sec:exp}. 


\paragraph{Lexicon-Based Conversion.} Here, we convert the  \texttt{uroman} outputs to native scripts using lexicon. Gemma-3-12B performs best in doi$\rightarrow$pan (63.3), while Sarvam-30B performs worst in urd$\rightarrow$snd (41.9). The gap between the best and worst results is 21.4 chrF++ points. All configurations perform better than both baselines discussed in section~\ref{sec:exp} but worse than direct translation using native-script LoRA adapters trained on the complete training set. In this setting, on average, Sarvam-30B loses 12.0 chrF++ points, while Gemma-3-12B loses 8.1 chrF++ points. This reverses the model ranking: although Sarvam-30B performs slightly better with native-script input, Gemma-3-12B performs better in every direction with \texttt{uroman}. One possible explanation is that Gemma-3-12B produces better \texttt{uroman} output than Sarvam-30B, which is designed primarily for native Indic scripts. Even the correct \texttt{uroman} references (oracle) achieve only 90.4 chrF++ after conversion.


\paragraph{MMS Zero-shot Decoding.} With MMS zero-shot decoding, Gemma-3-12B achieves the best result in doi$\rightarrow$pan with the trigram language model (63.6), while Sarvam-30B performs worst in snd$\rightarrow$urd with the lexicon only (30.6), a gap of 33.0 chrF++ points exists between the best and worst performing models. We attribute this to the language model's ability to disambiguate between native words that share the same \texttt{uroman} spelling, a capability that is entirely absent in the lexicon-only setup. However, even the trigram model improves on the lexicon-based conversion by only 0.4 chrF++ points on average for both models. All results beat both baselines with the unigram and trigram language models discussed in~\S\ref{sec:exp}.


\begin{table}[!ht]
\centering\footnotesize\setlength{\tabcolsep}{3pt}\renewcommand{\arraystretch}{0.9}
\begin{tabular}{lccc}
\toprule
\textbf{Directions} & \makecell{\textbf{Sarvam}\\\textbf{28k (P)}} & \makecell{\textbf{Gemma}\\\textbf{28k}} & \makecell{\textbf{Sarvam}\\\textbf{6k}} \\
\midrule
asm$\rightarrow$brx & 52.62 & \textbf{53.16} & 50.23 \\
brx$\rightarrow$asm & \textbf{52.72} & 49.28 & 51.06 \\
ben$\rightarrow$ory & \textbf{63.61} & 60.94 & 62.74 \\
ory$\rightarrow$ben & 61.33 & \textbf{61.45} & 60.26 \\
guj$\rightarrow$mar & 67.54 & \textbf{68.34} & 65.87 \\
mar$\rightarrow$guj & 68.28 & \textbf{68.89} & 66.63 \\
doi$\rightarrow$pan & \textbf{69.69} & 69.08 & 68.80 \\
pan$\rightarrow$doi & 62.21 & \textbf{63.28} & 60.05 \\
kan$\rightarrow$mal & 62.76 & \textbf{63.22} & 61.49 \\
mal$\rightarrow$kan & 64.22 & \textbf{64.35} & 62.65 \\
urd$\rightarrow$snd & 48.99 & \textbf{49.89} & 47.21 \\
snd$\rightarrow$urd & \textbf{61.44} & 59.86 & 60.27 \\
\midrule
\textbf{Average} & \textbf{61.28} & 60.98 & 59.77 \\
\bottomrule
\end{tabular}
\caption{Official open-track test chrF++ of our 3 runs (P: primary), as published by the organizers; chrF++ is the official ranking metric. Best run per direction in \textbf{bold.}}
\label{tab:test}
\end{table}

Based on the results on the dev set, we submit three runs per direction, all with native-script input using multilingual adapter: Sarvam-30B (primary) and Gemma-3-12B, both trained on the full data, and Sarvam-30B trained on 6k pairs per direction. The primary run has the best average, while Gemma-3-12B performs best in 8 of the 12 directions. The test averages are close to the average on the dev set, so our results carry over to unseen data.

\section{Conclusion}
Our results show that fine-tuning open LLMs is an effective approach to direct translation between neighbouring Indian languages: a single multilingual LoRA adapter, trained on native-script parallel data, clearly outperforms prompting, and our systems rank first in all 12 directions of the open track. We further show that romanization generally reduces translation quality, partly due to the loss of orthographic and linguistic information encoded in native scripts.

\section*{Limitations}

Our work has several limitations. \textbf{First}, each configuration is trained only once, with one epoch and without hyperparameter search, so small differences between models or settings (below about one point) should not be over-interpreted; future work should repeat the runs with different random seeds and test whether such differences are statistically significant. \textbf{Second}, the 28k runs select checkpoints on 600 of the 6,000 dev sentences, which may make their dev scores slightly optimistic, although the test scores suggest that the effect is small; likewise, the settings of the MMS zero-shot decoding are tuned on 25 of the 500 dev sentences per direction. A separate held-out set for model selection would avoid this overlap. \textbf{Third}, we evaluate only with chrF++, and a human evaluation might rank systems differently, particularly for the low-resource languages Bodo and Dogri. Finding native speakers to evaluate these languages remains challenging and is beyond the scope of this work. \textbf{Finally}, both of our strategies for converting back to the native script operate word by word and rarely repair word-boundary differences between \texttt{uroman} and native text. Our measured cost of the \texttt{uroman} route therefore includes conversion errors, as the oracle results show, and may overstate the loss caused by translating in \texttt{uroman} itself. Future work could use conversion methods that model whole sentences, such as neural transliteration models, to separate these effects clearly.

\section*{Acknowledgments}
We gratefully acknowledge computing time on JURECA at the J\"ulich Supercomputing Centre (JSC), granted through the WestAI project \texttt{westai0058}, and on the Julia~2 cluster of the University of W\"urzburg. We also thank Sukannya Purkayastha for her helpful comments and feedback on the paper.
\bibliography{custom}

\appendix
\section{Prompt Templates}
\label{app:prompts}
Figures~\ref{fig:prompt-zero} and~\ref{fig:prompt-few} show the zero-shot and the few-shot prompt. Words in braces are filled in for each direction, and all parts of the user message are separated by blank lines. For romanized input (\texttt{uroman} or \texttt{IndicXlit}), the source is described as ``\{source language\} (romanized in Latin script)''. Figures~\ref{fig:prompt-multi} and~\ref{fig:prompt-rom} show the prompts for training and decoding with the LoRA adapters: the multilingual adapters use the zero-shot prompt, and the romanization adapters a variant with \texttt{uroman} on both sides. During training, the assistant message is the reference translation, and the loss is computed on its tokens only. The messages are rendered with each model's chat template, with thinking disabled; for Sarvam-30B, we also append \texttt{<|nothink|>} to the user message and pre-fill an empty thinking block.

\begin{figure*}[!tp]
\centering\small
\fbox{\parbox{0.9\textwidth}{
{\bfseries System message}\\[2pt]
\texttt{You are a professional translator between Indian languages. Translate directly from the source language to the target language, without going through English or Hindi. Reply with the translation only, written in the \{target script\} script. No explanations, no transliteration, no notes.}\\[8pt]
{\bfseries User message}\\[2pt]
\texttt{Translate from \{source language\} (\{source script\} script) to \{target language\} (\{target script\} script).}\\[6pt]
\texttt{\{source language\}: \{source sentence\}}\\
\texttt{\{target language\}:}
}}
\caption{Zero-shot prompt.}
\label{fig:prompt-zero}

\vspace{12pt}

\fbox{\parbox{0.9\textwidth}{
{\bfseries System message}\\[2pt]
\texttt{You are a professional translator between Indian languages. Translate directly from the source language to the target language, without going through English or Hindi. Reply with the translation only, written in the \{target script\} script. No explanations, no transliteration, no notes.}\\[8pt]
{\bfseries User message}\\[2pt]
\texttt{Translate from \{source language\} (\{source script\} script) to \{target language\} (\{target script\} script).}\\[6pt]
\texttt{Examples:}\\[6pt]
\texttt{\{source language\}: \{example source 1\}}\\
\texttt{\{target language\}: \{example target 1\}}\\[2pt]
\texttt{\ldots}\\[2pt]
\texttt{\{source language\}: \{example source $k$\}}\\
\texttt{\{target language\}: \{example target $k$\}}\\[6pt]
\texttt{Now translate this sentence:}\\[6pt]
\texttt{\{source language\}: \{source sentence\}}\\
\texttt{\{target language\}:}
}}
\caption{Few-shot prompt with $k = 1$ or $3$ examples. The examples come from a fixed random pool of 200 short training pairs of the same direction and input script, and differ across input sentences.}
\label{fig:prompt-few}
\end{figure*}

\begin{figure*}[!tp]
\centering\small
\fbox{\parbox{0.9\textwidth}{
{\bfseries System message}\\[2pt]
\texttt{You are a professional translator between Indian languages. Translate directly from the source language to the target language, without going through English or Hindi. Reply with the translation only, written in the \{target script\} script. No explanations, no transliteration, no notes.}\\[8pt]
{\bfseries User message}\\[2pt]
\texttt{Translate from \{source language\} (\{source script\} script) to \{target language\} (\{target script\} script).}\\[6pt]
\texttt{\{source language\}: \{source sentence\}}\\
\texttt{\{target language\}:}\\[8pt]
{\bfseries Assistant message (training only)}\\[2pt]
\texttt{\{target sentence\}}
}}
\caption{Prompt for training and decoding with the multilingual adapters. For romanized input (\texttt{uroman} or \texttt{IndicXlit}), the source is described as ``(romanized in Latin script)''. During training, the loss is computed on the assistant message only; at inference, the model generates it.}
\label{fig:prompt-multi}

\vspace{12pt}

\fbox{\parbox{0.9\textwidth}{
{\bfseries System message}\\[2pt]
\texttt{You are a professional translator between Indian languages. Translate directly from the source language to the target language, without going through English or Hindi. Reply with the translation only, written in romanized form (Latin script). No explanations, no notes.}\\[8pt]
{\bfseries User message}\\[2pt]
\texttt{Translate from \{source language\} (romanized in Latin script) to \{target language\} (romanized in Latin script).}\\[6pt]
\texttt{\{source language\}: \{uroman source sentence\}}\\
\texttt{\{target language\}:}\\[8pt]
{\bfseries Assistant message (training only)}\\[2pt]
\texttt{\{uroman target sentence\}}
}}
\caption{Prompt for training and decoding with the romanization adapters, which translate entirely in \texttt{uroman}. During training, the loss is computed on the assistant message only; at inference, the model generates it.}
\label{fig:prompt-rom}
\end{figure*}

\section{Results for all six Models}
\label{app:full-results}
Tables~\ref{tab:results-full} and~\ref{tab:uroman-full} give the results of all six models.

\begin{table*}[p]
\centering\scriptsize\setlength{\tabcolsep}{3pt}\renewcommand{\arraystretch}{0.92}
\begin{adjustbox}{max width=\textwidth, max totalheight=0.82\textheight}
\begin{tabular}{lll cc ccc ccc ccc ccc ccc}
\toprule
 & & & \multicolumn{2}{c}{\textbf{Baselines}} & \multicolumn{3}{c}{\textbf{Zero-shot}} & \multicolumn{3}{c}{\textbf{1-shot}} & \multicolumn{3}{c}{\textbf{3-shot}} & \multicolumn{3}{c}{\textbf{LoRA (6k)}} & \multicolumn{3}{c}{\textbf{LoRA (28k)}} \\
\cmidrule(lr){4-5}\cmidrule(lr){6-8}\cmidrule(lr){9-11}\cmidrule(lr){12-14}\cmidrule(lr){15-17}\cmidrule(lr){18-20}
\textbf{Pair} & \textbf{Directions} & \textbf{Model} & Translit. & IT2-1B & nat. & uro. & xlit & nat. & uro. & xlit & nat. & uro. & xlit & nat. & uro. & xlit & nat. & uro. & xlit \\
\midrule
\multirow{12}{*}{Assamese--Bodo} & \multirow{6}{*}{asm$\rightarrow$brx} & Sarvam-30B & \multirow{6}{*}{23.9} & \multirow{6}{*}{37.6} & 7.7 & 2.2 & 4.4 & 12.0 & 7.5 & 7.9 & 9.4 & 11.9 & 6.9 & 51.2 & 47.9 & 49.4 & \textbf{53.5} & 51.8 & 52.3 \\
 &  & Gemma-3-12B &  &  & 4.6 & 6.2 & 5.0 & 8.3 & 8.5 & 8.3 & 10.4 & 9.5 & 9.5 & 42.6 & 36.5 & 33.0 & \underline{\textbf{54.1}} & 51.0 & 50.2 \\
 &  & Qwen3-14B &  &  & 6.2 & 8.6 & 8.3 & 19.2 & 9.3 & 10.5 & 17.2 & 10.2 & 11.3 & 26.8 & 34.1 & 32.0 & 51.1 & \textbf{51.2} & 50.0 \\
 &  & Tiny-Aya-Fire-3B &  &  & 6.6 & 5.4 & 10.8 & 9.1 & 9.3 & 8.9 & 10.5 & 11.2 & 12.9 & 25.1 & 22.7 & 21.0 & \textbf{42.0} & 39.4 & 38.1 \\
 &  & Llama-3.1-8B &  &  & 0.8 & 2.6 & 2.0 & 2.6 & 9.4 & 9.7 & 6.7 & 10.6 & 10.5 & 26.8 & 33.4 & 28.9 & \textbf{49.0} & 47.5 & 46.0 \\
 &  & Hunyuan-MT-7B &  &  & 8.6 & 7.5 & 7.2 & 8.6 & 7.7 & 8.1 & 8.5 & 7.3 & 7.7 & 28.2 & 33.7 & 31.6 & \textbf{51.8} & 49.9 & 48.6 \\
\addlinespace[2pt]
 & \multirow{6}{*}{brx$\rightarrow$asm} & Sarvam-30B & \multirow{6}{*}{26.0} & \multirow{6}{*}{39.1} & 21.3 & 6.2 & 11.7 & 40.1 & 10.8 & 26.1 & 38.8 & 12.2 & 26.9 & 53.3 & 45.1 & 48.4 & \underline{\textbf{55.5}} & 52.0 & 52.5 \\
 &  & Gemma-3-12B &  &  & 10.7 & 10.6 & 10.9 & 11.1 & 11.4 & 12.3 & 12.4 & 12.1 & 13.6 & 38.9 & 36.3 & 33.7 & \textbf{50.9} & 49.8 & 49.1 \\
 &  & Qwen3-14B &  &  & 11.3 & 10.7 & 12.2 & 21.7 & 11.7 & 13.1 & 22.5 & 13.3 & 14.2 & 34.8 & 35.9 & 34.3 & 48.8 & \textbf{49.6} & 48.5 \\
 &  & Tiny-Aya-Fire-3B &  &  & 7.8 & 7.8 & 8.3 & 8.1 & 7.6 & 8.2 & 8.9 & 7.8 & 9.6 & 27.3 & 21.2 & 22.5 & 39.7 & \textbf{40.7} & 38.1 \\
 &  & Llama-3.1-8B &  &  & 10.5 & 10.0 & 11.1 & 11.8 & 11.1 & 11.7 & 17.1 & 11.2 & 12.5 & 33.1 & 32.8 & 31.2 & \textbf{46.6} & 45.8 & 45.0 \\
 &  & Hunyuan-MT-7B &  &  & 2.9 & 4.8 & 6.3 & 7.9 & 8.3 & 8.6 & 6.7 & 8.0 & 8.5 & 35.4 & 35.1 & 33.6 & \textbf{49.4} & 49.1 & 48.2 \\
\addlinespace[3pt]
\multirow{12}{*}{Bengali--Odia} & \multirow{6}{*}{ben$\rightarrow$ory} & Sarvam-30B & \multirow{6}{*}{35.2} & \multirow{6}{*}{39.4} & 37.7 & 24.7 & 30.5 & 44.1 & 29.2 & 34.5 & 43.1 & 30.3 & 35.2 & 63.5 & 59.3 & 60.0 & \underline{\textbf{64.3}} & 61.9 & 62.2 \\
 &  & Gemma-3-12B &  &  & 31.2 & 27.2 & 26.2 & 36.2 & 28.0 & 29.9 & 42.1 & 29.4 & 30.7 & 57.9 & 55.0 & 54.3 & \textbf{62.1} & 60.4 & 59.4 \\
 &  & Qwen3-14B &  &  & 33.5 & 26.2 & 26.0 & 45.0 & 26.8 & 31.8 & 44.0 & 34.0 & 29.8 & 48.4 & 47.6 & 45.7 & \textbf{52.8} & 52.6 & 51.0 \\
 &  & Tiny-Aya-Fire-3B &  &  & 22.1 & 19.7 & 19.7 & 30.1 & 25.2 & 24.0 & 35.3 & 32.0 & 31.6 & 47.5 & 44.5 & 43.8 & \textbf{52.1} & 52.0 & 50.5 \\
 &  & Llama-3.1-8B &  &  & 22.3 & 18.6 & 16.9 & 22.8 & 19.3 & 17.5 & 24.0 & 19.3 & 19.1 & 39.1 & 38.5 & 36.1 & \textbf{44.5} & 43.7 & 42.6 \\
 &  & Hunyuan-MT-7B &  &  & 1.4 & 0.8 & 0.9 & 1.4 & 1.2 & 1.1 & 1.3 & 1.2 & 1.2 & 38.8 & 37.4 & 35.3 & \textbf{45.5} & 44.3 & 43.2 \\
\addlinespace[2pt]
 & \multirow{6}{*}{ory$\rightarrow$ben} & Sarvam-30B & \multirow{6}{*}{38.9} & \multirow{6}{*}{43.4} & 9.6 & 13.4 & 20.4 & 31.0 & 26.0 & 38.2 & 33.4 & 30.2 & 37.0 & 61.0 & 58.1 & 58.3 & \textbf{61.1} & 60.3 & 60.1 \\
 &  & Gemma-3-12B &  &  & 33.4 & 28.1 & 29.1 & 41.9 & 29.9 & 32.9 & 45.4 & 30.7 & 32.7 & 60.5 & 57.4 & 56.4 & \underline{\textbf{62.1}} & 61.0 & 60.4 \\
 &  & Qwen3-14B &  &  & 33.9 & 25.8 & 28.0 & 49.1 & 29.5 & 31.1 & 49.5 & 30.3 & 33.2 & 57.3 & 56.5 & 55.3 & 59.0 & \textbf{60.4} & 59.0 \\
 &  & Tiny-Aya-Fire-3B &  &  & 25.4 & 19.1 & 22.4 & 26.7 & 19.7 & 24.3 & 32.3 & 22.2 & 30.3 & 51.1 & 52.0 & 50.2 & 55.6 & \textbf{56.8} & 55.4 \\
 &  & Llama-3.1-8B &  &  & 36.1 & 25.2 & 25.5 & 38.2 & 26.3 & 31.9 & 42.5 & 27.2 & 35.0 & 54.2 & 52.6 & 50.8 & 55.9 & \textbf{57.8} & 56.0 \\
 &  & Hunyuan-MT-7B &  &  & 30.6 & 16.3 & 17.3 & 27.2 & 15.6 & 16.7 & 24.3 & 15.0 & 17.1 & 56.2 & 53.8 & 51.9 & 58.5 & \textbf{58.8} & 57.9 \\
\addlinespace[3pt]
\multirow{12}{*}{Gujarati--Marathi} & \multirow{6}{*}{guj$\rightarrow$mar} & Sarvam-30B & \multirow{6}{*}{35.6} & \multirow{6}{*}{47.8} & 16.5 & 15.2 & 18.6 & 33.8 & 22.7 & 27.2 & 32.6 & 24.9 & 30.5 & 65.4 & 60.5 & 61.1 & \textbf{66.7} & 64.0 & 63.9 \\
 &  & Gemma-3-12B &  &  & 44.5 & 28.6 & 31.0 & 44.1 & 30.6 & 31.9 & 44.0 & 31.4 & 33.1 & 65.9 & 59.5 & 58.6 & \underline{\textbf{67.8}} & 64.6 & 63.5 \\
 &  & Qwen3-14B &  &  & 39.8 & 25.2 & 27.2 & 44.8 & 27.1 & 32.7 & 43.9 & 27.5 & 31.6 & 58.3 & 56.9 & 55.2 & \textbf{62.9} & \textbf{62.9} & 62.2 \\
 &  & Tiny-Aya-Fire-3B &  &  & 44.6 & 19.1 & 24.4 & 51.2 & 20.3 & 28.4 & 53.3 & 26.4 & 30.3 & \textbf{62.9} & 53.0 & 53.2 & 61.9 & 59.2 & 58.2 \\
 &  & Llama-3.1-8B &  &  & 35.4 & 23.2 & 24.2 & 38.0 & 23.8 & 25.8 & 43.8 & 25.1 & 27.5 & 55.0 & 52.2 & 50.9 & 60.0 & \textbf{60.1} & 58.7 \\
 &  & Hunyuan-MT-7B &  &  & 36.2 & 14.9 & 16.3 & 41.9 & 15.4 & 17.1 & 41.1 & 15.2 & 16.8 & 63.0 & 55.1 & 53.6 & 61.9 & \textbf{63.2} & 61.8 \\
\addlinespace[2pt]
 & \multirow{6}{*}{mar$\rightarrow$guj} & Sarvam-30B & \multirow{6}{*}{37.3} & \multirow{6}{*}{47.1} & 43.7 & 21.5 & 28.2 & 59.1 & 30.1 & 46.5 & 57.9 & 34.9 & 44.3 & 67.6 & 63.6 & 64.6 & \textbf{68.9} & 66.9 & 66.9 \\
 &  & Gemma-3-12B &  &  & 48.8 & 30.5 & 34.3 & 49.7 & 32.4 & 35.7 & 49.9 & 33.9 & 37.0 & 67.3 & 62.2 & 61.5 & \underline{\textbf{69.2}} & 66.4 & 65.3 \\
 &  & Qwen3-14B &  &  & 41.3 & 28.3 & 32.5 & 55.1 & 28.3 & 41.0 & 54.0 & 29.4 & 38.3 & 58.8 & 57.0 & 55.0 & \textbf{63.0} & 62.4 & 61.4 \\
 &  & Tiny-Aya-Fire-3B &  &  & 46.4 & 20.7 & 30.5 & 50.0 & 22.4 & 31.4 & 50.3 & 25.2 & 32.6 & \textbf{64.5} & 54.9 & 55.9 & 63.3 & 61.6 & 60.3 \\
 &  & Llama-3.1-8B &  &  & 35.7 & 21.9 & 22.3 & 37.8 & 23.2 & 25.4 & 46.0 & 23.9 & 29.8 & 54.1 & 47.7 & 47.2 & \textbf{59.7} & 57.2 & 55.4 \\
 &  & Hunyuan-MT-7B &  &  & 33.6 & 13.6 & 15.9 & 33.3 & 13.9 & 16.5 & 26.2 & 13.1 & 16.2 & 59.0 & 52.0 & 49.9 & \textbf{62.3} & 59.5 & 58.9 \\
\addlinespace[3pt]
\multirow{12}{*}{Dogri--Punjabi} & \multirow{6}{*}{doi$\rightarrow$pan} & Sarvam-30B & \multirow{6}{*}{39.2} & \multirow{6}{*}{49.1} & 36.1 & 20.5 & 23.8 & 51.8 & 27.5 & 30.7 & 49.8 & 28.6 & 31.2 & 68.3 & 65.1 & 65.0 & \underline{\textbf{69.6}} & 68.1 & 68.5 \\
 &  & Gemma-3-12B &  &  & 38.0 & 29.3 & 31.2 & 39.7 & 31.8 & 34.3 & 41.1 & 33.4 & 35.6 & 66.1 & 63.5 & 63.2 & \textbf{68.8} & 68.1 & 67.4 \\
 &  & Qwen3-14B &  &  & 32.8 & 26.5 & 28.2 & 48.3 & 28.2 & 38.6 & 49.6 & 38.1 & 38.1 & 58.1 & 57.5 & 56.3 & \textbf{63.4} & 63.0 & 62.4 \\
 &  & Tiny-Aya-Fire-3B &  &  & 33.4 & 19.4 & 26.1 & 35.0 & 21.3 & 26.5 & 38.0 & 22.9 & 28.6 & 61.5 & 58.9 & 57.9 & 58.1 & \textbf{64.6} & 63.8 \\
 &  & Llama-3.1-8B &  &  & 29.0 & 23.0 & 24.9 & 31.0 & 25.2 & 28.3 & 38.9 & 25.8 & 33.5 & 55.9 & 51.4 & 53.3 & \textbf{61.9} & 61.3 & 59.9 \\
 &  & Hunyuan-MT-7B &  &  & 1.2 & 0.5 & 0.7 & 1.2 & 1.1 & 1.1 & 1.2 & 1.1 & 1.1 & 54.4 & 53.9 & 52.1 & \textbf{65.2} & 61.0 & 60.4 \\
\addlinespace[2pt]
 & \multirow{6}{*}{pan$\rightarrow$doi} & Sarvam-30B & \multirow{6}{*}{37.3} & \multirow{6}{*}{42.6} & 4.3 & 1.6 & 3.9 & 18.1 & 13.2 & 21.7 & 22.4 & 16.9 & 25.1 & 59.9 & 54.8 & 57.1 & \textbf{62.7} & 60.7 & 61.0 \\
 &  & Gemma-3-12B &  &  & 2.8 & 3.2 & 3.7 & 21.8 & 15.0 & 16.8 & 25.9 & 20.7 & 22.9 & 59.7 & 58.5 & 57.7 & \underline{\textbf{63.8}} & 62.1 & 62.3 \\
 &  & Qwen3-14B &  &  & 21.6 & 19.0 & 21.4 & 37.3 & 20.5 & 25.3 & 36.1 & 22.8 & 26.4 & 53.4 & 57.0 & 55.8 & 61.6 & \textbf{61.9} & 61.8 \\
 &  & Tiny-Aya-Fire-3B &  &  & 12.3 & 7.8 & 16.5 & 27.3 & 14.9 & 21.1 & 32.8 & 24.7 & 30.3 & 54.7 & 50.2 & 50.3 & \textbf{59.5} & 58.1 & 57.8 \\
 &  & Llama-3.1-8B &  &  & 9.6 & 16.0 & 20.3 & 23.3 & 18.3 & 22.8 & 26.9 & 20.1 & 24.7 & 52.5 & 55.8 & 55.8 & \textbf{61.0} & 60.9 & \textbf{61.0} \\
 &  & Hunyuan-MT-7B &  &  & 20.8 & 12.3 & 14.6 & 20.5 & 10.7 & 13.7 & 19.8 & 10.6 & 13.4 & 53.5 & 54.7 & 54.8 & \textbf{61.2} & 61.0 & 61.0 \\
\addlinespace[3pt]
\multirow{12}{*}{Kannada--Malayalam} & \multirow{6}{*}{kan$\rightarrow$mal} & Sarvam-30B & \multirow{6}{*}{30.3} & \multirow{6}{*}{35.8} & 34.3 & 16.2 & 23.3 & 45.9 & 22.7 & 37.6 & 46.1 & 25.2 & 38.1 & 60.1 & 55.4 & 58.8 & \underline{\textbf{61.7}} & 58.8 & 59.4 \\
 &  & Gemma-3-12B &  &  & 23.4 & 17.5 & 19.5 & 19.5 & 17.9 & 19.3 & 22.4 & 18.5 & 20.9 & 56.4 & 49.1 & 49.2 & \textbf{59.3} & 54.8 & 55.2 \\
 &  & Qwen3-14B &  &  & 30.0 & 16.8 & 18.8 & 41.4 & 17.9 & 25.0 & 42.0 & 18.9 & 23.7 & 48.5 & 45.0 & 44.4 & \textbf{54.8} & 52.8 & 52.5 \\
 &  & Tiny-Aya-Fire-3B &  &  & 25.3 & 14.1 & 15.4 & 35.3 & 15.2 & 21.0 & 36.2 & 23.9 & 25.5 & 43.9 & 37.4 & 36.6 & 43.9 & \textbf{45.2} & 43.9 \\
 &  & Llama-3.1-8B &  &  & 26.0 & 14.5 & 16.1 & 29.4 & 16.1 & 19.4 & 38.4 & 17.2 & 26.5 & 45.2 & 38.4 & 39.5 & \textbf{50.2} & 48.6 & 47.9 \\
 &  & Hunyuan-MT-7B &  &  & 2.9 & 2.4 & 2.3 & 3.0 & 2.7 & 2.4 & 2.9 & 2.5 & 2.3 & 38.3 & 37.0 & 36.9 & \textbf{50.0} & 49.3 & 48.7 \\
\addlinespace[2pt]
 & \multirow{6}{*}{mal$\rightarrow$kan} & Sarvam-30B & \multirow{6}{*}{30.4} & \multirow{6}{*}{36.1} & 10.9 & 8.4 & 13.2 & 38.0 & 15.2 & 36.9 & 39.8 & 17.9 & 39.0 & 61.7 & 50.6 & 59.2 & \underline{\textbf{62.9}} & 57.2 & 61.0 \\
 &  & Gemma-3-12B &  &  & 33.1 & 15.3 & 19.2 & 35.0 & 17.5 & 21.3 & 35.6 & 18.3 & 22.8 & 59.5 & 48.2 & 49.4 & \textbf{61.7} & 55.6 & 55.9 \\
 &  & Qwen3-14B &  &  & 30.9 & 15.4 & 18.1 & 39.1 & 17.4 & 28.1 & 38.0 & 18.5 & 24.6 & 51.5 & 45.8 & 46.4 & \textbf{55.9} & 53.6 & 53.2 \\
 &  & Tiny-Aya-Fire-3B &  &  & 26.3 & 13.9 & 15.6 & 31.5 & 14.6 & 17.9 & 36.3 & 23.4 & 26.1 & 45.1 & 35.6 & 35.9 & \textbf{45.5} & 44.6 & 43.6 \\
 &  & Llama-3.1-8B &  &  & 24.8 & 13.0 & 14.3 & 26.7 & 13.6 & 17.4 & 37.2 & 15.2 & 22.8 & 47.7 & 36.1 & 40.0 & \textbf{52.5} & 48.8 & 48.0 \\
 &  & Hunyuan-MT-7B &  &  & 25.4 & 13.8 & 15.5 & 24.6 & 14.4 & 16.1 & 23.9 & 14.1 & 16.0 & 49.8 & 42.7 & 42.1 & \textbf{55.2} & 52.0 & 51.0 \\
\addlinespace[3pt]
\multirow{12}{*}{Urdu--Sindhi} & \multirow{6}{*}{urd$\rightarrow$snd} & Sarvam-30B & \multirow{6}{*}{27.4} & \multirow{6}{*}{24.6} & 3.7 & 1.0 & 3.6 & 11.3 & 6.0 & 13.5 & 14.7 & 9.1 & 16.1 & 47.6 & 39.6 & 45.0 & \textbf{50.0} & 46.2 & 48.0 \\
 &  & Gemma-3-12B &  &  & 0.6 & 0.6 & 0.6 & 0.8 & 0.6 & 3.0 & 1.3 & 0.8 & 1.2 & 45.9 & 43.9 & 45.4 & \underline{\textbf{50.3}} & 49.0 & 48.9 \\
 &  & Qwen3-14B &  &  & 2.8 & 8.7 & 9.7 & 18.3 & 10.5 & 17.3 & 21.1 & 13.1 & 19.1 & 45.0 & 41.6 & 42.9 & \textbf{49.1} & 47.4 & 47.6 \\
 &  & Tiny-Aya-Fire-3B &  &  & 8.2 & 0.9 & 2.6 & 12.2 & 10.0 & 10.8 & 18.7 & 16.5 & 17.6 & 39.2 & 34.4 & 38.1 & \textbf{45.0} & 42.5 & 43.4 \\
 &  & Llama-3.1-8B &  &  & 8.0 & 8.8 & 11.2 & 13.1 & 9.8 & 12.3 & 15.1 & 10.8 & 13.1 & 45.9 & 42.0 & 43.4 & \textbf{48.6} & 47.6 & 48.1 \\
 &  & Hunyuan-MT-7B &  &  & 14.1 & 8.8 & 10.7 & 14.1 & 8.5 & 10.4 & 14.1 & 8.4 & 10.2 & 46.0 & 41.2 & 42.0 & \textbf{50.0} & 47.6 & 48.1 \\
\addlinespace[2pt]
 & \multirow{6}{*}{snd$\rightarrow$urd} & Sarvam-30B & \multirow{6}{*}{30.0} & \multirow{6}{*}{34.5} & 8.9 & 5.6 & 8.3 & 20.7 & 14.8 & 19.5 & 29.1 & 19.4 & 23.6 & 59.9 & 56.5 & 54.7 & \underline{\textbf{61.9}} & 59.8 & 58.6 \\
 &  & Gemma-3-12B &  &  & 20.1 & 15.4 & 15.2 & 26.9 & 20.8 & 21.2 & 28.6 & 22.8 & 23.1 & 57.9 & 55.9 & 52.5 & \textbf{61.7} & 60.1 & 58.8 \\
 &  & Qwen3-14B &  &  & 21.4 & 16.6 & 16.6 & 32.8 & 19.0 & 19.4 & 31.7 & 20.6 & 20.3 & 56.3 & 54.0 & 50.8 & \textbf{60.3} & 58.9 & 57.1 \\
 &  & Tiny-Aya-Fire-3B &  &  & 18.3 & 13.7 & 15.6 & 21.9 & 15.6 & 17.8 & 22.7 & 18.6 & 21.3 & 52.0 & 48.5 & 45.7 & \textbf{54.6} & \textbf{54.6} & 52.5 \\
 &  & Llama-3.1-8B &  &  & 19.9 & 15.8 & 15.8 & 21.7 & 17.4 & 18.4 & 24.1 & 18.4 & 20.0 & 54.2 & 48.5 & 47.1 & \textbf{58.1} & 56.6 & 54.7 \\
 &  & Hunyuan-MT-7B &  &  & 15.6 & 13.5 & 14.7 & 14.9 & 12.7 & 13.6 & 11.0 & 10.2 & 11.9 & 56.0 & 51.9 & 49.7 & \textbf{60.8} & 58.9 & 56.8 \\
\midrule
\textbf{Average} &  & Sarvam-30B & 32.6 & 39.8 & 19.6 & 11.4 & 15.8 & 33.8 & 18.8 & 28.4 & 34.8 & 21.8 & 29.5 & 59.9 & 54.7 & 56.8 & 61.6 & 59.0 & 59.5 \\
$\Delta$ vs.\ nat. &  & Sarvam-30B &  &  &  & -8.2 & -3.7 &  & -15.0 & -5.5 &  & -13.0 & -5.3 &  & -5.2 & -3.1 &  & -2.6 & -2.0 \\
\textbf{Average} &  & Gemma-3-12B & 32.6 & 39.8 & 24.3 & 17.7 & 18.8 & 27.9 & 20.4 & 22.2 & 29.9 & 21.8 & 23.6 & 56.6 & 52.2 & 51.2 & 61.0 & 58.6 & 58.0 \\
$\Delta$ vs.\ nat. &  & Gemma-3-12B &  &  &  & -6.5 & -5.4 &  & -7.5 & -5.7 &  & -8.1 & -6.3 &  & -4.4 & -5.3 &  & -2.4 & -2.9 \\
\textbf{Average} &  & Qwen3-14B & 32.6 & 39.8 & 25.5 & 19.0 & 20.6 & 37.7 & 20.5 & 26.2 & 37.5 & 23.1 & 25.9 & 49.8 & 49.1 & 47.8 & 56.9 & 56.4 & 55.6 \\
$\Delta$ vs.\ nat. &  & Qwen3-14B &  &  &  & -6.5 & -4.9 &  & -17.2 & -11.5 &  & -14.4 & -11.6 &  & -0.7 & -1.9 &  & -0.5 & -1.3 \\
\textbf{Average} &  & Tiny-Aya-Fire-3B & 32.6 & 39.8 & 23.0 & 13.5 & 17.3 & 28.2 & 16.3 & 20.0 & 31.3 & 21.2 & 24.7 & 47.9 & 42.8 & 42.6 & 51.8 & 51.6 & 50.5 \\
$\Delta$ vs.\ nat. &  & Tiny-Aya-Fire-3B &  &  &  & -9.6 & -5.7 &  & -11.8 & -8.2 &  & -10.0 & -6.5 &  & -5.1 & -5.3 &  & -0.2 & -1.3 \\
\textbf{Average} &  & Llama-3.1-8B & 32.6 & 39.8 & 21.5 & 16.0 & 17.1 & 24.7 & 17.8 & 20.1 & 30.0 & 18.7 & 22.9 & 47.0 & 44.1 & 43.7 & 54.0 & 53.0 & 52.0 \\
$\Delta$ vs.\ nat. &  & Llama-3.1-8B &  &  &  & -5.4 & -4.4 &  & -6.9 & -4.6 &  & -11.3 & -7.1 &  & -2.9 & -3.3 &  & -1.0 & -2.0 \\
\textbf{Average} &  & Hunyuan-MT-7B & 32.6 & 39.8 & 16.1 & 9.1 & 10.2 & 16.5 & 9.3 & 10.5 & 15.1 & 8.9 & 10.2 & 48.2 & 45.7 & 44.5 & 56.0 & 54.6 & 53.7 \\
$\Delta$ vs.\ nat. &  & Hunyuan-MT-7B &  &  &  & -7.0 & -5.9 &  & -7.2 & -6.1 &  & -6.2 & -4.9 &  & -2.5 & -3.8 &  & -1.4 & -2.3 \\
\bottomrule
\end{tabular}
\end{adjustbox}
\caption{Per-direction chrF++ of all six models (Sarvam-30B, Gemma-3-12B-it, Qwen3-14B, Tiny-Aya-Fire-3B, Llama-3.1-8B-Instruct and Hunyuan-MT-7B) on the official dev set (500 sentences per direction). \textit{Baselines}: \textit{Translit.}: source converted into the target script with~\texttt{IndicXlit}, no translation (floor); \textit{IT2-1B}: the dedicated NMT model IndicTrans2-1B, zero-shot (no fine-tuning) on native-script input. Source script fed to the model: \textit{nat.}\ = original; \textit{uro.}\ = romanized with \texttt{uroman} (deterministic, phonemic); \textit{xlit} = romanized with~\texttt{IndicXlit} (learned, colloquial). Targets are always generated in the native-script. \textit{LoRA (6k)}: adapter trained on 6,000 pairs per direction; \textit{LoRA (28k)}: adapter trained on the full official training set (28,000 pairs per direction). LoRA adapters are trained jointly on all 12 directions. $\Delta$ rows: romanized minus native input. Best setting per direction and model in \textbf{bold}; best overall per direction \underline{underlined.}}
\label{tab:results-full}
\end{table*}
\begin{table*}[p]
\centering\scriptsize\setlength{\tabcolsep}{4pt}\renewcommand{\arraystretch}{0.92}
\begin{adjustbox}{max width=\textwidth, max totalheight=0.86\textheight}
\begin{tabular}{lll cc ccc}
\toprule
\textbf{Pair} & \textbf{Directions} & \textbf{Model} & \makecell{\textbf{Uroman Output}\\\textbf{Evaluation}} & \makecell{\textbf{Lexicon-Based}\\\textbf{Conversion}} & \multicolumn{3}{c}{\textbf{MMS Zero-shot Decoding}} \\
\cmidrule(lr){6-8}
 & & & & & lexicon only & + unigram LM & + trigram LM \\
\midrule
\multirow{14}{*}{Assamese--Bodo} & \multirow{7}{*}{asm$\rightarrow$brx} & Sarvam-30B & 43.2 & 42.6 & 36.6 & 42.6 & 43.1 \\
 &  & Gemma-3-12B & 48.2 & 47.4 & 40.8 & 47.5 & 48.0 \\
 &  & Qwen3-14B & 48.6 & \textbf{47.7} & 41.0 & \textbf{47.8} & 48.3 \\
 &  & Tiny-Aya-Fire-3B & 36.2 & 35.9 & 31.2 & 35.8 & 36.3 \\
 &  & Llama-3.1-8B & 46.2 & 45.6 & 39.0 & 45.7 & 46.2 \\
 &  & Hunyuan-MT-7B & \textbf{48.7} & \textbf{47.7} & \textbf{41.4} & \textbf{47.8} & \textbf{48.4} \\
 &  & \textit{Oracle} & -- & \textit{90.5} & \textit{78.1} & \textit{91.5} & \textit{91.8} \\
\addlinespace[2pt]
 & \multirow{7}{*}{brx$\rightarrow$asm} & Sarvam-30B & 41.1 & 42.8 & 35.1 & 42.7 & 43.1 \\
 &  & Gemma-3-12B & 43.8 & 45.2 & 37.1 & 44.8 & 45.1 \\
 &  & Qwen3-14B & 42.3 & 43.6 & 35.9 & 43.3 & 43.6 \\
 &  & Tiny-Aya-Fire-3B & 31.8 & 33.9 & 28.0 & 33.7 & 34.1 \\
 &  & Llama-3.1-8B & 40.9 & 42.4 & 34.6 & 42.3 & 42.6 \\
 &  & Hunyuan-MT-7B & \textbf{44.2} & \textbf{45.6} & \textbf{38.5} & \textbf{45.4} & \textbf{45.6} \\
 &  & \textit{Oracle} & -- & \textit{91.5} & \textit{75.7} & \textit{92.2} & \textit{92.4} \\
\addlinespace[3pt]
\multirow{14}{*}{Bengali--Odia} & \multirow{7}{*}{ben$\rightarrow$ory} & Sarvam-30B & 55.0 & 55.4 & 44.5 & 55.2 & 55.6 \\
 &  & Gemma-3-12B & \textbf{58.6} & \textbf{57.6} & \textbf{46.8} & \textbf{57.8} & \textbf{58.0} \\
 &  & Qwen3-14B & 57.0 & 56.6 & 45.8 & 56.4 & 56.7 \\
 &  & Tiny-Aya-Fire-3B & 51.4 & 52.0 & 42.1 & 51.9 & 52.2 \\
 &  & Llama-3.1-8B & 55.9 & 50.2 & 43.4 & 50.6 & 54.8 \\
 &  & Hunyuan-MT-7B & 56.3 & 49.8 & 43.7 & 50.2 & 55.2 \\
 &  & \textit{Oracle} & -- & \textit{92.1} & \textit{72.2} & \textit{92.8} & \textit{93.1} \\
\addlinespace[2pt]
 & \multirow{7}{*}{ory$\rightarrow$ben} & Sarvam-30B & 51.2 & 51.6 & 44.6 & 51.4 & 51.9 \\
 &  & Gemma-3-12B & \textbf{55.2} & \textbf{54.6} & \textbf{47.7} & \textbf{54.6} & \textbf{55.1} \\
 &  & Qwen3-14B & 53.9 & 53.7 & 46.6 & 53.6 & 54.0 \\
 &  & Tiny-Aya-Fire-3B & 49.5 & 50.0 & 43.3 & 49.7 & 50.5 \\
 &  & Llama-3.1-8B & 53.1 & 52.9 & 46.3 & 52.8 & 53.2 \\
 &  & Hunyuan-MT-7B & 52.4 & 52.2 & 45.6 & 52.3 & 52.7 \\
 &  & \textit{Oracle} & -- & \textit{91.3} & \textit{80.0} & \textit{92.0} & \textit{92.4} \\
\addlinespace[3pt]
\multirow{14}{*}{Gujarati--Marathi} & \multirow{7}{*}{guj$\rightarrow$mar} & Sarvam-30B & 56.7 & 55.7 & 48.9 & 56.0 & 56.6 \\
 &  & Gemma-3-12B & \textbf{58.9} & \textbf{57.0} & \textbf{50.8} & \textbf{57.1} & \textbf{57.7} \\
 &  & Qwen3-14B & 58.2 & 56.2 & 50.0 & 56.5 & 57.0 \\
 &  & Tiny-Aya-Fire-3B & 50.4 & 49.6 & 43.8 & 49.7 & 50.4 \\
 &  & Llama-3.1-8B & 55.6 & 54.1 & 48.1 & 54.4 & 54.8 \\
 &  & Hunyuan-MT-7B & 57.7 & 55.7 & 49.7 & 55.9 & 56.5 \\
 &  & \textit{Oracle} & -- & \textit{89.2} & \textit{80.3} & \textit{90.5} & \textit{90.8} \\
\addlinespace[2pt]
 & \multirow{7}{*}{mar$\rightarrow$guj} & Sarvam-30B & 57.7 & 57.6 & 48.0 & 57.7 & 58.1 \\
 &  & Gemma-3-12B & \textbf{60.6} & \textbf{59.5} & \textbf{50.4} & \textbf{59.8} & \textbf{60.3} \\
 &  & Qwen3-14B & 59.9 & 58.6 & 49.8 & 58.9 & 59.5 \\
 &  & Tiny-Aya-Fire-3B & 53.2 & 53.2 & 44.8 & 53.3 & 53.9 \\
 &  & Llama-3.1-8B & 57.1 & 56.0 & 47.8 & 56.3 & 57.0 \\
 &  & Hunyuan-MT-7B & 58.2 & 57.2 & 48.6 & 57.5 & 58.0 \\
 &  & \textit{Oracle} & -- & \textit{91.2} & \textit{79.1} & \textit{92.1} & \textit{92.4} \\
\addlinespace[3pt]
\multirow{14}{*}{Dogri--Punjabi} & \multirow{7}{*}{doi$\rightarrow$pan} & Sarvam-30B & 58.6 & 59.5 & 46.2 & 59.0 & 59.6 \\
 &  & Gemma-3-12B & \textbf{63.9} & \textbf{63.3} & \textbf{50.3} & \textbf{63.1} & \textbf{63.6} \\
 &  & Qwen3-14B & 63.5 & 62.8 & 50.0 & 62.6 & 63.1 \\
 &  & Tiny-Aya-Fire-3B & 56.1 & 56.6 & 43.7 & 56.2 & 56.9 \\
 &  & Llama-3.1-8B & 62.5 & 62.0 & 49.4 & 61.9 & 62.4 \\
 &  & Hunyuan-MT-7B & 63.2 & 62.5 & 50.1 & 62.4 & 62.8 \\
 &  & \textit{Oracle} & -- & \textit{94.4} & \textit{75.7} & \textit{94.8} & \textit{95.0} \\
\addlinespace[2pt]
 & \multirow{7}{*}{pan$\rightarrow$doi} & Sarvam-30B & 54.9 & 55.6 & 44.6 & 55.3 & 56.0 \\
 &  & Gemma-3-12B & \textbf{59.1} & \textbf{59.1} & \textbf{47.4} & \textbf{58.9} & \textbf{59.3} \\
 &  & Qwen3-14B & 58.4 & 58.5 & 47.1 & 58.2 & 58.7 \\
 &  & Tiny-Aya-Fire-3B & 53.2 & 54.5 & 43.4 & 54.0 & 54.7 \\
 &  & Llama-3.1-8B & 57.1 & 57.4 & 46.0 & 57.0 & 57.5 \\
 &  & Hunyuan-MT-7B & 58.3 & 58.3 & 46.6 & 58.2 & 58.5 \\
 &  & \textit{Oracle} & -- & \textit{93.0} & \textit{73.6} & \textit{93.2} & \textit{93.5} \\
\addlinespace[3pt]
\multirow{14}{*}{Kannada--Malayalam} & \multirow{7}{*}{kan$\rightarrow$mal} & Sarvam-30B & 43.8 & 43.5 & 41.5 & 43.1 & 43.8 \\
 &  & Gemma-3-12B & 46.1 & \textbf{44.4} & \textbf{43.4} & \textbf{44.3} & \textbf{44.9} \\
 &  & Qwen3-14B & 45.3 & 43.5 & 42.6 & 43.4 & 43.9 \\
 &  & Tiny-Aya-Fire-3B & 36.7 & 36.9 & 34.9 & 36.0 & 36.6 \\
 &  & Llama-3.1-8B & 43.5 & 42.5 & 41.3 & 42.2 & 42.8 \\
 &  & Hunyuan-MT-7B & \textbf{46.2} & 44.1 & 43.2 & 44.0 & 44.6 \\
 &  & \textit{Oracle} & -- & \textit{82.0} & \textit{80.9} & \textit{83.1} & \textit{83.4} \\
\addlinespace[2pt]
 & \multirow{7}{*}{mal$\rightarrow$kan} & Sarvam-30B & 42.8 & 42.8 & 42.2 & 42.8 & 43.4 \\
 &  & Gemma-3-12B & \textbf{46.8} & \textbf{46.4} & \textbf{45.5} & \textbf{46.2} & \textbf{46.8} \\
 &  & Qwen3-14B & 46.6 & 46.2 & 45.1 & 46.1 & 46.4 \\
 &  & Tiny-Aya-Fire-3B & 36.8 & 37.2 & 36.6 & 36.9 & 37.7 \\
 &  & Llama-3.1-8B & 43.6 & 43.4 & 43.0 & 43.2 & 43.7 \\
 &  & Hunyuan-MT-7B & 46.0 & 45.9 & 44.8 & 46.0 & 46.3 \\
 &  & \textit{Oracle} & -- & \textit{85.6} & \textit{83.5} & \textit{86.5} & \textit{86.9} \\
\addlinespace[3pt]
\multirow{14}{*}{Urdu--Sindhi} & \multirow{7}{*}{urd$\rightarrow$snd} & Sarvam-30B & 39.3 & 41.9 & 31.6 & 41.7 & 42.1 \\
 &  & Gemma-3-12B & \textbf{44.6} & \textbf{46.4} & \textbf{35.5} & \textbf{46.5} & \textbf{46.8} \\
 &  & Qwen3-14B & 43.8 & 45.8 & 34.6 & 45.5 & 45.9 \\
 &  & Tiny-Aya-Fire-3B & 35.9 & 39.1 & 29.3 & 38.6 & 39.3 \\
 &  & Llama-3.1-8B & 41.8 & 44.1 & 33.4 & 43.9 & 44.2 \\
 &  & Hunyuan-MT-7B & 42.8 & 45.0 & 33.8 & 44.7 & 45.1 \\
 &  & \textit{Oracle} & -- & \textit{91.4} & \textit{67.3} & \textit{91.9} & \textit{92.1} \\
\addlinespace[2pt]
 & \multirow{7}{*}{snd$\rightarrow$urd} & Sarvam-30B & 39.9 & 45.9 & 30.6 & 45.8 & 46.7 \\
 &  & Gemma-3-12B & \textbf{48.8} & \textbf{53.7} & \textbf{36.2} & \textbf{53.8} & \textbf{54.4} \\
 &  & Qwen3-14B & 46.6 & 51.7 & 34.0 & 51.5 & 52.1 \\
 &  & Tiny-Aya-Fire-3B & 37.2 & 43.8 & 29.4 & 43.6 & 44.4 \\
 &  & Llama-3.1-8B & 45.6 & 50.7 & 34.1 & 50.8 & 51.4 \\
 &  & Hunyuan-MT-7B & 47.1 & 52.5 & 36.0 & 52.5 & 53.1 \\
 &  & \textit{Oracle} & -- & \textit{92.8} & \textit{61.6} & \textit{93.7} & \textit{94.0} \\
\addlinespace[2pt]
\midrule
\multirow{7}{*}{\textbf{Average}} &  & Sarvam-30B & 48.7 & 49.6 & 41.2 & 49.4 & 50.0 \\
 &  & Gemma-3-12B & \textbf{52.9} & \textbf{52.9} & \textbf{44.3} & \textbf{52.9} & \textbf{53.3} \\
 &  & Qwen3-14B & 52.0 & 52.1 & 43.5 & 52.0 & 52.4 \\
 &  & Tiny-Aya-Fire-3B & 44.0 & 45.2 & 37.5 & 45.0 & 45.6 \\
 &  & Llama-3.1-8B & 50.2 & 50.1 & 42.2 & 50.1 & 50.9 \\
 &  & Hunyuan-MT-7B & 51.8 & 51.4 & 43.5 & 51.4 & 52.2 \\
 &  & \textit{Oracle} & -- & \textit{90.4} & \textit{75.7} & \textit{91.2} & \textit{91.5} \\
\bottomrule
\end{tabular}
\end{adjustbox}
\caption{Per-direction chrF++ of all six models for translating via  \texttt{uroman} (joint LoRA adapters, full 28k training data, official dev set, 500 sentences per direction). \textit{Uroman Output Evaluation}: adapter trained with  \texttt{uroman} input and output, scored against  \texttt{uroman}-romanized references. \textit{Lexicon-Based Conversion}: the  \texttt{uroman} output converted to native script word by word with a lexicon built from the training data (most frequent native spelling of each  \texttt{uroman} word). \textit{MMS Zero-shot Decoding}: the  \texttt{uroman} output converted with the decoding of MMS zero-shot \citep{10888774}, i.e., lexicon-constrained beam search without a language model, or with a unigram or trigram language model trained on the native-script training data. The lexicon-Based conversion and the MMS zero-shot decoding are scored against the native references. \textit{Oracle}: the conversions applied to the gold  \texttt{uroman} references. The  \texttt{uroman} output evaluation is not directly comparable to the other columns; for native-script translation, see the LoRA (28k) columns of Table~\ref{tab:results-full}. Best model per direction and column in \textbf{bold;} -- = not applicable.}
\label{tab:uroman-full}
\end{table*}

\section{Implementation Details}
\label{app:impl}

\subsection{Prompting and Decoding}
All LLMs decode greedily, with at most 256 new tokens, and the prompts are rendered with each model's chat template, with thinking disabled (Appendix~\ref{app:prompts}). For few-shot prompting, the pool of each direction consists of the first 200 training pairs with a source of fewer than 300 characters, after shuffling with a fixed seed; the $i$-th input sentence uses the pairs at positions $7i, \ldots, 7i+k-1$ of the pool (modulo 200). Before scoring, we keep only the first non-empty line of each model output and remove thinking blocks, quotation marks and language labels.

\subsection{LoRA Fine-Tuning}\label{imp_lora}
All LoRA adapters use rank 32, $\alpha=64$ and dropout 0.05 on the attention projections, a learning rate of $2\cdot10^{-4}$ with cosine decay and 3\% warm-up, an effective batch size of 32, one epoch and bf16 weights; this gives 10.3M trainable parameters for Sarvam-30B and 48.4M for Gemma-3-12B. Training examples are truncated to at most 256 tokens in the 6k runs and 320 tokens in the 28k runs. Every 200 steps, we compute the loss on held-out sentences and keep the best checkpoint; the 28k runs use 600 of the official dev sentences for this, the 6k runs a separate set of 2,400 sentences.

\subsection{Romanization and MMS Zero-shot Decoding}
We romanize the data with \texttt{uroman}, using the \texttt{uroman} code of each language, and with \texttt{IndicXlit}. As \texttt{IndicXlit} has no model for Dogri and for Sindhi in Devanagari script, we use its Hindi model to romanize these 2 languages; this only converts the script and involves no translation through Hindi. The \texttt{uroman} references for Uroman Output Evaluation are produced in the same way as the romanized training data. For the MMS zero-shot decoding, we tune the language-model weight, the word score and the emission confidence on 25 dev sentences per direction of the 6 models' outputs, as MMS zero-shot does. The selected settings are a language-model weight of 0.5 (unigram and trigram), a word score of 1.0, and an emission confidence of 0.2 (lexicon only and trigram) or 0.05 (unigram), with a beam size of 500.

\section{Computational Resources}
\label{app:compute}
Prompting and the 6k runs use the Julia~2 cluster of the University of W\"urzburg, with two NVIDIA L40 or L40S GPUs per job: a prompting job takes between about 10 minutes and 2 hours, and a 6k run between about 2 (Hunyuan-MT-7B) and 20 hours (Sarvam-30B). The complete training data runs use JURECA-DC at the J\"ulich Supercomputing Centre, with one node of four NVIDIA H100 GPUs per run, and take about 6 (Llama-3.1-8B) to 29 hours (Sarvam-30B). For Sarvam-30B we disable gradient checkpointing, as recomputation can route tokens to different experts and fail PyTorch's consistency check. The MMS zero-shot decoding experiment runs on CPUs only; tuning and decoding for all six models and the oracle take about 70 minutes with 60 parallel processes.

\end{document}